\documentclass[10pt,letterpaper,twocolumn]{article}
\usepackage[letterpaper,left=0.82in,right=0.82in,top=0.78in,bottom=0.78in,headheight=20pt,headsep=11pt,footskip=23pt]{geometry}
\usepackage[T1]{fontenc}
\usepackage{fix-cm}
\usepackage{newtxtext}
\usepackage{amsmath,amssymb,mathtools}
\usepackage[scaled=0.98]{sourcesanspro}
\usepackage{graphicx,booktabs,xcolor,microtype}
\usepackage{tikz}
\usepackage{algorithm,algorithmic}
\usepackage{caption,titlesec,fancyhdr,enumitem,needspace}
\usepackage[authoryear,round]{natbib}
\usepackage{stfloats}
\usepackage{flushend}
\raggedend
\usepackage{hyperref}
\usepackage[capitalize,noabbrev]{cleveref}
\definecolor{accent}{HTML}{8A5F5C}
\definecolor{ink}{HTML}{452F2F}
\definecolor{quiet}{HTML}{665653}
\definecolor{mist}{HTML}{FAF9F5}
\definecolor{rulegrey}{HTML}{CFBDB5}
\definecolor{rosewood}{HTML}{8A5F5C}
\definecolor{deep}{HTML}{7E4747}
\definecolor{slate}{HTML}{756E70}
\definecolor{planner}{HTML}{514B59}
\definecolor{rose}{HTML}{F3E3E0}
\definecolor{hair}{HTML}{CFBDB5}
\definecolor{grid}{HTML}{E8DFD9}
\definecolor{warm}{HTML}{CA8C45}
\definecolor{gold}{HTML}{925411}
\definecolor{apricot}{HTML}{FAEDD9}
\definecolor{neutral}{HTML}{ECE9EE}
\definecolor{before}{HTML}{6790B6}
\definecolor{after}{HTML}{E48737}

\newcommand{\papername}{LazyRUA: Why Plan Again When You Can Act?}
\hypersetup{pdftitle={\papername},
  pdfauthor={Waikit Xiu, Zhiwei Chen, Boyuan Zheng, Jiye Liu, Yuanhao Bai, Zhongtao Rao, Ziyu Lin, Qiang Lu, Mingyang Zhao, Haoang Li, Xinhu Zheng},
  colorlinks=true,citecolor=accent,linkcolor=accent,urlcolor=accent}
\setlist[itemize]{leftmargin=1.25em,itemsep=0.28em,topsep=0.15em,parsep=0pt,label=\textcolor{accent}{\small\textbullet}}
\titleformat{\section}{\bfseries\color{accent}\fontsize{14}{16}\selectfont}{\textcolor{accent}{\thesection}}{0.54em}{}
\titleformat{\subsection}{\bfseries\color{ink}\fontsize{11.6}{13}\selectfont}{\thesubsection}{0.48em}{}
\titleformat{\paragraph}[runin]{\bfseries\color{ink}}{}{0pt}{}
\titlespacing*{\section}{0pt}{9pt plus 2pt minus 2pt}{4pt}
\titlespacing*{\subsection}{0pt}{7pt plus 1pt minus 1pt}{3pt}
\titlespacing*{\paragraph}{0pt}{4pt plus 1pt minus 1pt}{.48em}
\renewcommand{\headrule}{\hbox{\color{rulegrey}\rule{\headwidth}{.4pt}}}
\fancypagestyle{opening}{\fancyhf{}\renewcommand{\headrulewidth}{0pt}\renewcommand{\headrule}{}\fancyfoot[C]{\sffamily\small\color{quiet}\thepage}}
\renewenvironment{abstract}{%
  \par{\centering\fontsize{12.5}{14}\selectfont\bfseries\color{accent} Abstract\par}%
  \vspace{2pt}\fontsize{10.1}{11.8}\selectfont\ignorespaces}{\par}
\newcommand{\inst}[1]{\textsuperscript{\color{accent}#1}}
\newcommand{\credit}[2]{\mbox{#1\inst{#2}}}
\newcommand{\emblem}[3][0bp 0bp 0bp 0bp]{%
  \raisebox{-.5\height}{\includegraphics[trim=#1,clip,height=#3]{graphs/institutions/#2.pdf}}}
\newcommand{\institutions}{%
  \makebox[\linewidth][l]{%
    \emblem{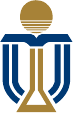}{24pt}\hspace{9pt}%
    \emblem[0bp 0bp 350bp 0bp]{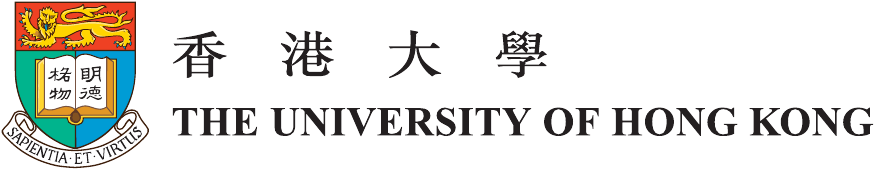}{22pt}\hspace{9pt}%
    \emblem{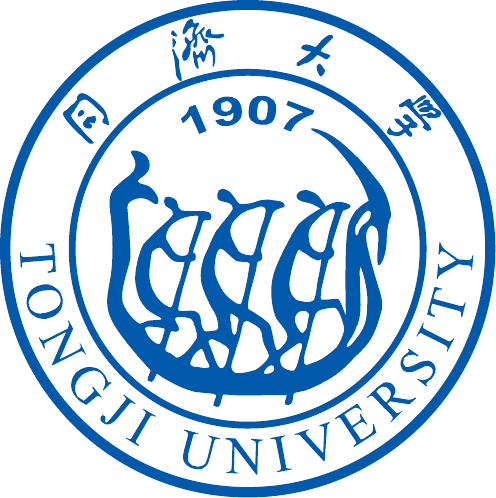}{21pt}\hspace{9pt}%
    \emblem[3.30bp 0bp 3.30bp 0bp]{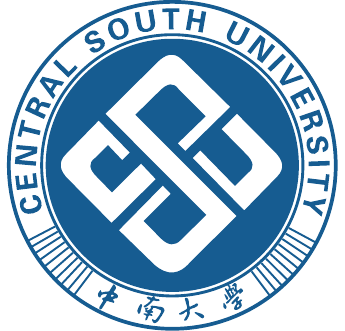}{21pt}\hspace{9pt}%
    \emblem{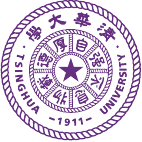}{21pt}\hspace{9pt}%
    \emblem{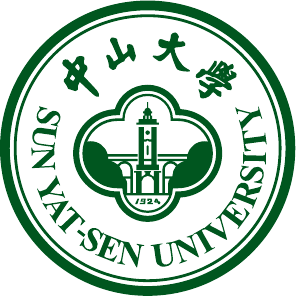}{21pt}\hspace{9pt}%
    \emblem{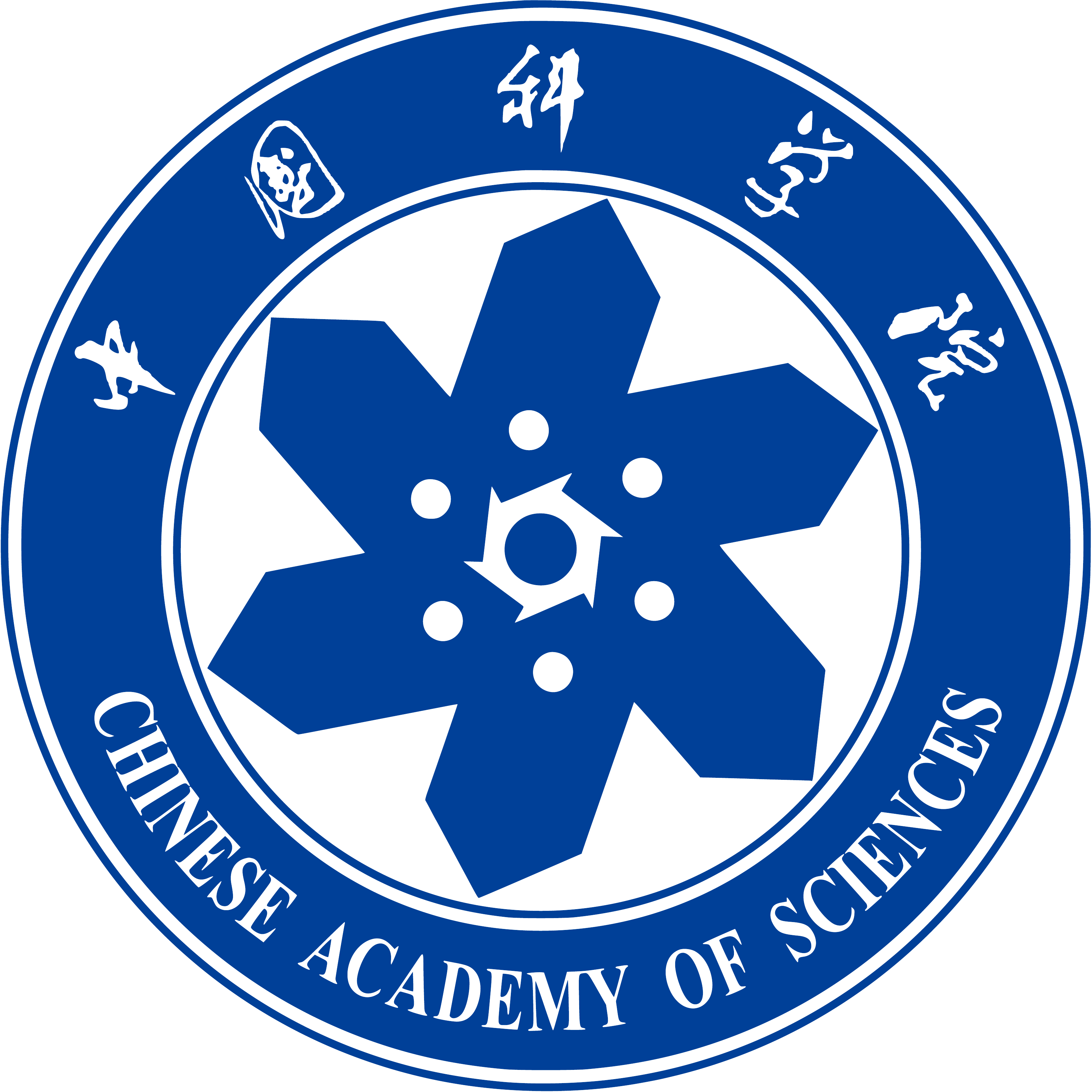}{21pt}\hspace{10pt}%
    \emblem{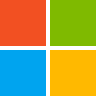}{16.5pt}}}
\newlength{\omegacapheight}
\newcommand{\omegamark}{%
  \settoheight{\omegacapheight}{L}%
  \raisebox{0pt}[14pt][4pt]{\resizebox{!}{\omegacapheight}{%
    \begin{tikzpicture}[x=1pt,y=1pt,xslant=.15]
      \fill[accent]
        (0,21.5)
        .. controls (-11.9,21.5) and (-20,13.6) .. (-20,3.1)
        .. controls (-20,-5.1) and (-15.4,-11.3) .. (-7,-13.9)
        -- (-7,-16.4) -- (-14.3,-16.4)
        .. controls (-17,-16.4) and (-17.4,-15.3) .. (-18.3,-10.6)
        -- (-22.2,-10.6) -- (-20.8,-21.5) -- (-3.3,-21.5) -- (-3.3,-12.5)
        .. controls (-9.7,-10) and (-12.1,-5.3) .. (-12.1,3.1)
        .. controls (-12.1,13.4) and (-7.8,18.1) .. (0,18.1)
        .. controls (7.8,18.1) and (12.1,13.4) .. (12.1,3.1)
        .. controls (12.1,-5.3) and (9.7,-10) .. (3.3,-12.5)
        -- (3.3,-21.5) -- (20.8,-21.5) -- (22.2,-10.6) -- (18.3,-10.6)
        .. controls (17.4,-15.3) and (17,-16.4) .. (14.3,-16.4)
        -- (7,-16.4) -- (7,-13.9)
        .. controls (15.4,-11.3) and (20,-5.1) .. (20,3.1)
        .. controls (20,13.6) and (11.9,21.5) .. cycle;
    \end{tikzpicture}}}}

\newcommand{\frontmatterblock}{%
\begin{minipage}{\textwidth}
\setlength{\parskip}{0pt}
\centering
\institutions\par
\vspace{6pt}
{\color{accent}\hrule height .8pt}
\vspace{13pt}
{\fontsize{16}{19}\selectfont\bfseries\color{accent}\omegamark\hspace{.22em}\papername\par}
\vspace{12pt}
{\color{accent}\hrule height .8pt}
\vspace{12pt}
{\fontsize{11.6}{14.2}\selectfont\bfseries\color{accent}
\credit{Waikit Xiu}{1,2,*}\quad
\credit{Zhiwei Chen}{1,*}\quad
\credit{Boyuan Zheng}{1}\quad
\credit{Jiye Liu}{1,3}\quad
\credit{Yuanhao Bai}{1,4}\par
\credit{Zhongtao Rao}{1,8}\quad
\credit{Ziyu Lin}{5}\quad
\credit{Qiang Lu}{6}\quad
\credit{Mingyang Zhao}{7}\quad
\credit{Haoang Li}{1}\quad
\credit{Xinhu Zheng}{1,\ensuremath{\dagger}}\par}
\vspace{5pt}
{\fontsize{9.8}{11.6}\selectfont
\inst{1}\,The Hong Kong University of Science and Technology (Guangzhou)\qquad
\inst{2}\,The University of Hong Kong\par
\inst{3}\,Tongji University\qquad
\inst{4}\,Central South University\qquad
\inst{5}\,Tsinghua University\qquad
\inst{6}\,Sun Yat-sen University\par
\inst{7}\,Academy of Mathematics and Systems Science, Chinese Academy of Sciences\qquad\inst{8}\,Microsoft Research\par}
\vspace{3pt}
{\small \inst{*}\,Equal contribution\qquad\inst{\ensuremath{\dagger}}\,Corresponding author\par}
\vspace{10pt}
\captionsetup{hypcap=false}
\includegraphics[width=\linewidth]{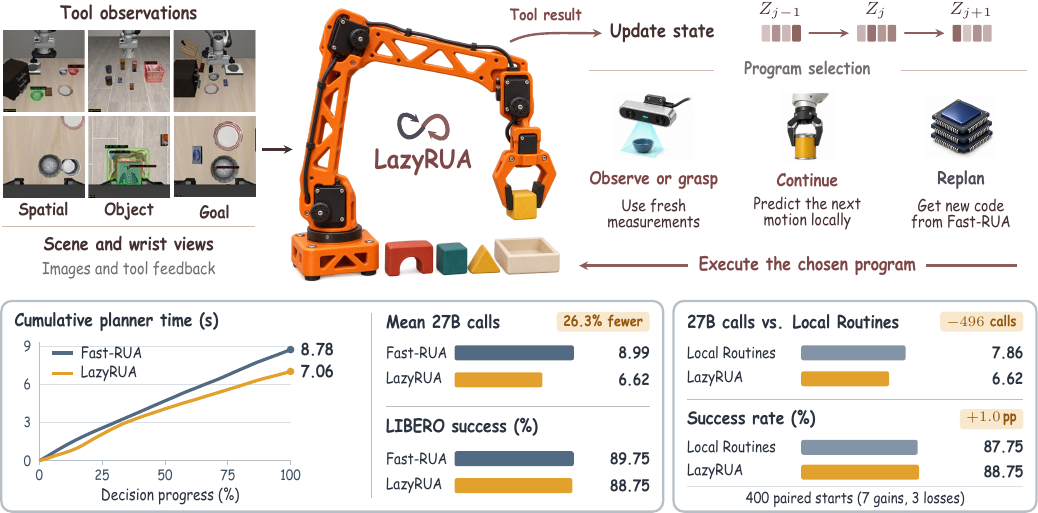}\par
\captionof{figure}{\textbf{Local execution and selective replanning.} LazyRUA can request a measurement, confirm a grasp or construct a continuation from the latest evidence. The planner takes over when no valid local program is available. Below, cumulative planner time is averaged over 400 LIBERO episodes at equal fractions of each episode's decision turns. The right panel compares LazyRUA with observation and grasp routines alone. Gains and losses count paired outcomes.}
\label{fig:teaser}
\par\vspace{10pt}
\end{minipage}}
\AtBeginDocument{\fontsize{10}{11.35}\selectfont\setlength{\parskip}{3pt plus 1pt minus 0.5pt}}
\usepackage{placeins}
\begin{document}
\twocolumn[\frontmatterblock]
\thispagestyle{opening}

\begin{abstract}
Robot-use agents often query a vision-language planner after each tool interaction. New observations frequently change motion parameters while leaving the intended operation unchanged. Replanning at every turn therefore repeats high-level computation. We introduce LazyRUA, a selective replanning framework that lets a single planner call guide multiple rounds of sensing and action. A lightweight controller updates a compact planner representation with each tool result. Paired counterfactual supervision teaches the controller how execution outcomes affect the planner's hidden representation and choice of operation. LazyRUA constructs programs from fresh measurements and queries the planner when no local program passes the execution checks. Across 400 paired LIBERO episodes, LazyRUA retains 355 of Fast-RUA's 359 successes while reducing planner calls by 26.3\% and active time per episode by 11.0\%. The call budget for 50\% completion falls from seven to four per episode.
\end{abstract}

\section{Introduction}

Vision-language models (VLMs) can reason over visual observations and natural language instructions to select robot skills and generate code~\citep{ahn2022saycan,huang2022inner,liang2023code} or predict actions directly~\citep{kim2024openvla,black2024pio}. Recent robot-use agents (RUAs) expose perception and manipulation capabilities as callable tools~\citep{chu2026openrua,yuan2026unirua,lai2026xharness}. A vision-language planner writes programs that invoke these tools based on the task instruction and scene observations. It then uses the images and messages returned by each program to generate the next one. This closes the control loop but ties the frequency of high-level planning to that of tool feedback.

Frequent planner calls impose a substantial computational cost on RUAs. In our LIBERO evaluation, Fast-RUA~\citep{guo2026fastrua} averages 8.99 planner calls per episode, spending 8.78\,s on planning out of 15.04\,s of active time. Prefix caching, speculative decoding, and concise outputs reduce the cost of individual calls~\citep{guo2026fastrua,zheng2023sglang,leviathan2023fast,chen2026dflash}, while asynchronous inference overlaps planning with motion~\citep{black2025rtc,qian2026specrua}. Action queues, cached corrections, and adaptive horizons allow robots to execute multiple actions between predictions~\citep{yao2026flashrua,lin2026reflex,li2026ca3c}. However, some actions depend on spatial measurements obtained during execution, limiting how far ahead the planner can specify an action sequence. In a conventional RUA loop, the robot must wait for these measurements and query the planner again to generate the next program.

Although motion parameters depend on fresh observations, high-level intent often persists across several interactions. When generating the current program, the planner may already have made some decisions about subsequent operations. Yet the program specifies what to execute in the current turn and may leave those subsequent decisions implicit. Since the planner jointly encodes the task instruction, scene observations, and interaction history before decoding, we hypothesize that its hidden states retain decision-relevant information beyond what the program expresses. Reusing this information across turns requires modeling how it changes with execution feedback, since an unexpected outcome can alter the intended operation.

We introduce \textbf{LazyRUA}, a selective replanning framework that reuses planner representations across turns (\cref{fig:teaser}). A lightweight Transformer controller uses tool feedback to update a compact decision representation extracted from the planner's hidden state. To learn how execution outcomes affect subsequent decisions, we introduce \emph{paired counterfactual supervision}. Starting from the same simulator state and interaction history, we execute a grasp twice, varying only the height at which the gripper closes. We query the frozen planner on both outcomes and train the controller to match the resulting differences in the planner's chosen operation and hidden representation. Even when the planner selects the same operation in both cases, differences in its representation provide supervision beyond the action labels. LazyRUA combines the updated representation with fresh measurements to select the next operation, determine motion parameters, and construct a program locally. It queries the planner only when no local program passes the applicable confidence, contact, and geometry checks.

Using the same frozen 27B planner, LazyRUA matches Fast-RUA's success rates on Spatial and Object. Across 400 LIBERO starts, it achieves 88.75\% success versus 89.75\% for Fast-RUA with 26.3\% fewer calls and 11.0\% less active time. Compared with a variant that handles only observation and grasping locally, LazyRUA makes 496 fewer planner calls and completes four more episodes.

\Needspace{4\baselineskip}
Our main contributions are as follows.
\begin{itemize}
    \item \textbf{Selective replanning.} LazyRUA decouples tool feedback from planner calls by combining retained planning information with fresh measurements to construct local programs.

    \item \textbf{Cross-turn representation reuse.} We train a lightweight controller with paired counterfactual supervision to jointly model how execution outcomes affect the planner's hidden representation and operation selection.

    \item \textbf{Planning efficiency.} LazyRUA reduces the call budget for 50\% completion by 42.9\%. It completes 52.5\% of episodes within four planner calls, whereas Fast-RUA first reaches the 50\% threshold at seven.
\end{itemize}

\fontsize{10.1}{11.8}\selectfont
\begin{figure*}[t]
\centering
\includegraphics[width=\textwidth]{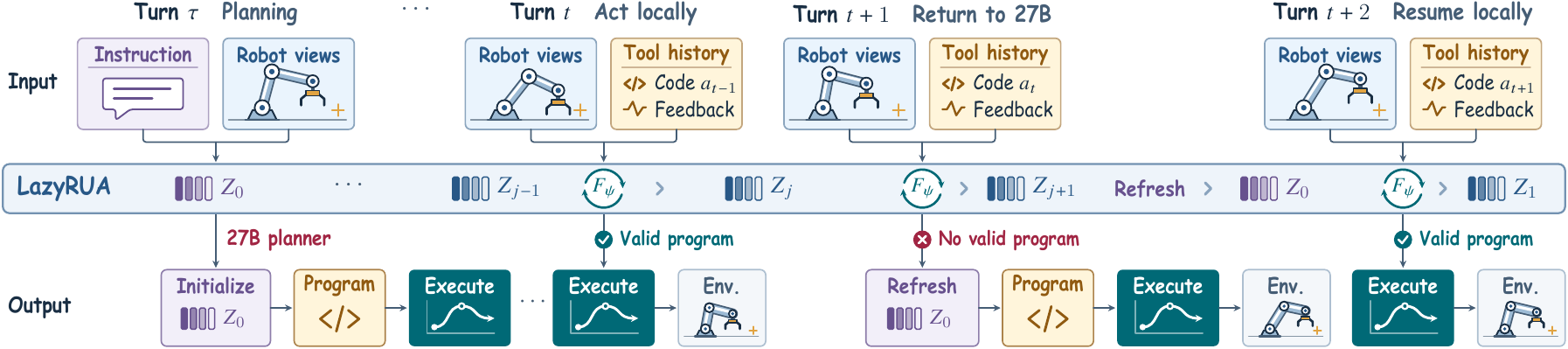}
\caption{\textbf{Plan reuse and selective replanning.} A planner request at turn \(\tau\) initializes four slots \(Z_0\) from the prompt before decoding. Each ring applies the same update \(F_\psi\) to the slots, the program that ran and its result. A valid local program can act on the new measurements immediately. At \(t+1\) no local program qualifies, so the planner reads the intervening history and supplies both a fresh initialization and a program. Observation routines can also run before the first planner request.}
\label{fig:framework}
\end{figure*}

\section{Related Work}

\paragraph{Programs for robot control.}
Language-guided systems express intent through skill sequences \citep{ahn2022saycan}, programs \citep{singh2022progprompt,liang2023code} and spatial constraints \citep{huang2023voxposer,huang2024rekep}. Programs can encode several motions in a single call. When execution reveals new information, an agent can incorporate it into a revised plan \citep{huang2022inner,yao2023react} or draw on acquired procedures \citep{wang2023voyager}. In RUAs, the same tool interface supports measurement and motion \citep{chu2026openrua,yuan2026unirua,guo2026fastrua}. LazyRUA exploits the interval between a measurement becoming available and the next request. It uses that measurement to fill in a new program locally whenever the operation has sufficient support.

\paragraph{Temporal structure in robot policies.}
Action chunks and diffusion policies produce motion over multiple control steps \citep{zhao2023act,chi2023diffusion}. Real-time chunking overlaps inference with execution \citep{black2025rtc}, and adaptive horizons adjust how long execution continues \citep{li2026ca3c}. Other approaches retain visual history \citep{shi2025memoryvla,yu2026divide}, reuse visual tokens \citep{xu2025vlacache}, exploit repeated actions \citep{tan2025thinktwice,lin2026reflex} or switch between levels of reasoning \citep{lin2025onetwovla,zhou2026apexio}. A tool program can span a single camera query or a long movement. We update the local controller at a program return, when the agent can interpret the result in light of the operation it attempted.

\paragraph{Allocating inference across decisions.}
Cascades and routers select a model for each request \citep{chen2023frugal,ong2024route,zhu2024fast}. Prefix caching amortizes prompt processing \citep{gim2023promptcache,zheng2023sglang}, and speculative decoding reduces sequential work \citep{leviathan2023fast,chen2023specsample,cai2024medusa,li2024eagle,chen2026dflash}. In robot agents, FlashRUA monitors queued actions \citep{yao2026flashrua}, SpecRUA overlaps speculation with execution \citep{qian2026specrua}, and X-Harness invokes a vision-language model for fault recovery \citep{lai2026xharness}. Our decision concerns the availability of a valid program. Its code may depend on a measurement absent from the preceding prompt. Local generation removes a request and leaves inference optimizations available for calls that remain.

\section{Method}
\label{sec:method}

\subsection{Problem Formulation}
\label{sec:architecture}

A robot-use agent receives an instruction \(u\) and an initial observation \(o_0\). At turn \(t\), it chooses one executable program \(a_t\). The program may call several perception or motion tools before returning images and messages \(o_{t+1}\). We append the program and its result to the transcript,
\begin{equation}
 H_0=(u,o_0),\qquad H_{t+1}=H_t\mathbin{\Vert}(a_t,o_{t+1}).
 \label{eq:history}
\end{equation}
A conventional robot-use agent asks a vision-language planner \(\mathcal{P}\) for \(a_t\) at every turn. Our goal is to reduce cumulative planning time while preserving task completion. Because a feasible move can lengthen a trajectory, we measure both over complete episodes.

\paragraph{Plan reuse across turns.}
LazyRUA maintains two records with different roles (\cref{fig:framework}). The measurement record \(M_t\) contains object locations, their ages, gripper pose, contact and previously occupied locations. Tools supply these quantities directly. A separate state \(Z_j\) captures context from the most recent planner request and the next \(j\) tool results. The agent can use this context to choose an operation while drawing its coordinates from \(M_t\). We call this \emph{plan reuse}. The agent constructs each program after seeing the result of the preceding one.

\subsection{Feedback-Conditioned Local Execution}
\label{sec:local}

\paragraph{Binding the instruction.}
The local interface binds source and destination phrases to objects that the tools can measure. This binding determines which operations have a local implementation. For example, with several objects and a shared receptacle, the planner chooses and grasps the next object. Local transport becomes available once the object is held. A shared surface may require choosing a separate landing site for each item. The planner handles these instructions throughout, as well as instructions for which the interface cannot establish a supported binding.

\paragraph{Observation and grasp routines.}
A local routine first proposes an observation or a grasp. A 64-unit GRU \citep{cho2014gru,chung2014empirical} tracks the interaction history and selects perception tools and camera views. It can request an object measurement or a wrist view before the first planner call. A 40-unit GRU uses paired measurements to estimate grasp coordinates and score a grasp attempt, drawing on the distinction between grasp pose and feasibility \citep{sundermeyer2021contact,fang2022anygrasp}. A grasp proposal also requires confirmation from the planner-conditioned state. The executor checks the descent and contact before lifting.

\paragraph{Constructing a continuation.}
When the routines offer no program, the controller can select an operation and supply a normalized displacement \(d_j\). A template translates these predictions into calls to the robot interface. For transport, let \(c_x,c_y\) denote the measured destination center in meters. The motion target is
\begin{equation}
 r_t=(c_x+0.1d_{j,x},\ c_y+0.1d_{j,y},\ 0.2+0.2d_{j,z}).
 \label{eq:render}
\end{equation}
Thus the horizontal target follows the latest measurement, while the controller can adjust the offset and travel height. The transport program measures the destination again if the motion succeeds. A subsequent release program can use this reading and opens the gripper only after a successful descent. The controller does not commit to release at the time of transport.

\subsection{Planner-Conditioned State Updates}
\label{sec:loop}

\paragraph{Initializing from a prompt.}
At a planner call on turn \(\tau\), we capture the final-layer prompt representation \(z_\tau\in\mathbb{R}^{5120}\) \emph{before decoding}. The code enters the next update after execution. We center \(z_\tau\), project it onto 64 principal directions fitted to training representations, rescale each coordinate and clip it to \([-4,4]\). An affine map and layer normalization transform the resulting vector \(\Pi(z_\tau)\) into four slots,
\begin{equation}
 Z_0=\operatorname{Init}_{\psi}(\Pi(z_\tau))\in\mathbb{R}^{4\times96}.
 \label{eq:init}
\end{equation}
Extraction uses the planner's existing forward pass. The slots are local to the interval between two planner requests.

\paragraph{Updating from the action and its outcome.}
At the next decision, a token \(x_t\) encodes the executed tool calls, motion coordinates, feedback flags and geometric features of \(M_t\). The flags distinguish reports such as holding, empty closure or slip. A second token \(v_t\) summarizes the first and last returned views, each pooled to \(4\times4\) values per channel. Separate linear projections map both tokens to width 96. With learned role embeddings \(E\), a shared four-head Transformer block \(F_\psi\) with feedforward width 192 updates the slots,
\begin{equation}
 Z_j=\operatorname{LN}\!\left(F_\psi([Z_{j-1},x_t,v_t]+E)_{1:4}\right).
 \label{eq:state}
\end{equation}
The index \(j\) counts results incorporated since the last request, including results on turns when an observation routine takes priority. We allow up to four updates per initialization. A routine can still obtain measurements after that limit.

\paragraph{Predicting the next operation.}
Two affine maps read the first and second slots,
\begin{equation}
 p_j=\operatorname{softmax}(g_a(Z_j^{(1)})),\quad
 d_j=\tanh(g_d(Z_j^{(2)})).
 \label{eq:heads}
\end{equation}
The eight labels are \emph{defer}, \emph{inspect}, \emph{reacquire}, \emph{transport}, \emph{lower}, \emph{release}, \emph{lift} and \emph{contact}. The first label supplies no continuation. The last can confirm a routine's grasp proposal. The other labels select templates subject to their execution requirements.

\begin{figure}[t]
\centering
\includegraphics[width=\columnwidth]{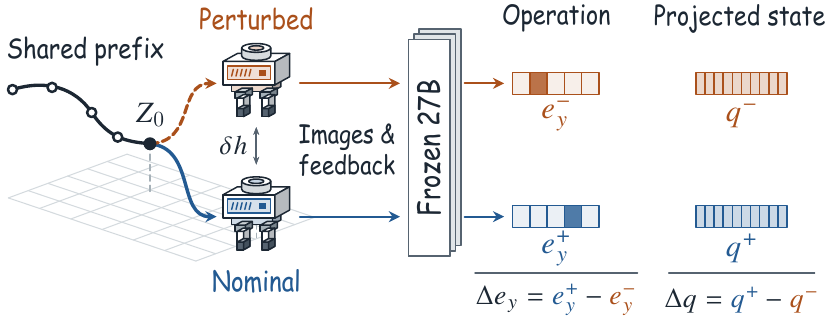}
\caption{\textbf{Counterfactual supervision.} Two executions share the same simulator state and planner prompt up to an intervention on closure height. The frozen planner processes each result. Their difference supplies targets for the change in operation and the change in projected prompt representation.}
\label{fig:grasp-pair}
\end{figure}

\subsection{Counterfactual Representation Learning}
\label{sec:training}

A single trajectory shows only one response to a given history. Paired executions let us supervise how much the next decision should change when an intervention alters the outcome.

\paragraph{Paired executions.}
We restore the same simulator state before closure and compare the nominal action with a branch that raises the gripper by 9\,cm before closing (\cref{fig:grasp-pair}). Both branches start from the same prompt representation. We query the frozen planner on their respective outcomes. We retain pairs even when both grasps succeed. A shared next operation then supplies a zero target for the change in the operation label, while the planner representations can still differ.

\paragraph{Learning from individual turns.}
Each training window starts at a recorded planner prompt and contains up to four subsequent results. For update \(j\), we map the next recorded program to an operation label \(y_j\) and, when its motion fits a template, a displacement target \(d_j^\star\). The projected next prompt gives a target \(q_j\) for a training head that reconstructs \(\hat q_j\) from all four slots. With \(m_j\) marking a valid displacement and \(L_\delta\) denoting smooth \(L_1\) loss with transition point \(\delta\), the turn terms are
\begin{equation}
 \ell_j=\mathrm{CE}_w(p_j,y_j)+2.5m_j L_{0.12}(d_j,d_j^\star)
             +0.5L_1(\hat q_j,q_j).
 \label{eq:turnloss}
\end{equation}
We average each term over its own valid positions. Class weights scale with inverse square root frequency, clipped to \([0.55,2.5]\).

\paragraph{Learning differences between outcomes.}
At the first update after the intervention, let \(\Delta\) denote nominal minus perturbed values, with \(e_y\) the one-hot operation label. We add the mean paired loss
\begin{equation}
 \ell_{\rm pair}=0.4 L_1(\Delta\hat q,\Delta q)
      +0.5\|\Delta p-\Delta e_y\|_2^2.
 \label{eq:pairloss}
\end{equation}
Only training uses the paired branches and reconstruction head. At deployment the agent sees one outcome.

\begin{algorithm}[t]
\caption{LazyRUA at tool boundaries}
\label{alg:loop}
\small
\renewcommand{\algorithmicrequire}{\textbf{Input}}
\begin{algorithmic}[1]
\REQUIRE Instruction \(u\), initial views \(o_0\), frozen planner \(\mathcal P\)
\STATE \(H\gets(u,o_0)\), \(\ j\gets 4\) \hfill \emph{No planner state yet}
\REPEAT
 \STATE \(M\gets\operatorname{ReadMeasurements}(H)\)
 \STATE \(b\gets\operatorname{ProposeRoutine}(H,M)\)
 \STATE Set \(p,d\) to unavailable
 \IF{\(j<4\) and a new tool result is available}
    \STATE \((x,v)\gets\operatorname{EncodeResult}(H,M)\)
    \STATE \(Z\gets\operatorname{Update}_\psi(Z,x,v)\), \(\ j\gets j+1\)
    \STATE \((p,d)\gets\operatorname{Readout}(Z)\)
    \IF{no routine proposed a program}
        \STATE \(b\gets\operatorname{Continue}(p,d,M)\)
    \ENDIF
 \ENDIF
 \IF{\(b\) exists and \(\operatorname{Valid}(b,p,H,M)\)}
    \STATE \(a\gets b\) \hfill \emph{Act locally}
 \ELSE
    \STATE \((a,z)\gets\mathcal P(H)\) \hfill \emph{Program and prompt state}
    \STATE \(Z\gets\operatorname{Init}_\psi(\Pi(z))\), \(\ j\gets 0\)
 \ENDIF
 \STATE \(o\gets\operatorname{Execute}(a)\), \(\ H\gets H\mathbin{\Vert}(a,o)\)
\UNTIL{the task ends or the execution budget runs out}
\end{algorithmic}
\end{algorithm}
\subsection{Validity Checks and Planner Refresh}
\label{sec:validity}

Let \(b_t\) denote the selected local candidate, and set \(V_t=1\) only when a candidate exists and passes all applicable checks. The policy is
\begin{equation}
 a_t=\begin{cases}
 b_t & \text{if }V_t=1,\\
 \mathcal{P}_{\rm prog}(H_t) & \text{otherwise}.
 \end{cases}
 \label{eq:route}
\end{equation}
Replanning follows from program validity. The controller receives no direct label for the need to replan.

\paragraph{Operation and contact.}
A continuation requires a fresh update whose most probable operation has probability at least \(0.65\). For a routine's grasp proposal, the winning label must be \emph{contact} at the same threshold. This prediction concerns the proposed action. A later transport or release also requires actual evidence of holding the object and a known gripper pose.

\paragraph{Geometry and progress.}
Placement operations require a destination measured within the last ten turns and clearance from occupied sites. For example, the transport target must lie within 7.2\,cm of the destination center in the horizontal plane and clear the destination by at least 6.5\,cm vertically. The interface checks workspace bounds and rejects blocked moves, repeated local commands and redundant inspection requests. An empty closure precludes transport but can support reacquisition.

\paragraph{Refresh.}
If the candidate fails, the planner receives the transcript including local programs and their results. It produces the next program and refreshes the slots from the new prompt. The common transcript format permits prefix caching. Valid local programs run without planner verification (\cref{alg:loop}).
\section{Experiments}
\label{sec:experiments}

\begin{table*}[!t]
\centering
\caption{\textbf{Planner demand and task completion on 400 paired LIBERO starts.} Each suite has 100 starts. Calls and times are means over all episodes, including failures. \(P\), \(D\) and \(A\) denote planner, decision and active time. Speedup divides the Fast-RUA mean by the corresponding method mean.}
\label{tab:main}
\small
\setlength{\tabcolsep}{1.8pt}
\renewcommand{\arraystretch}{1.00}
\begin{tabular*}{\textwidth}{@{\extracolsep{\fill}}l*{11}{c}@{}}
\toprule
&\multicolumn{5}{c}{Task success (\%) \(\uparrow\)} & \multicolumn{4}{c}{Per episode \(\downarrow\)} & \multicolumn{2}{c}{Speedup \(\uparrow\)}\\
\cmidrule(lr){2-6}\cmidrule(lr){7-10}\cmidrule(l){11-12}
Method & Spatial & Object & Goal & Long & Overall & Calls & \(P\) (s) & \(D\) (s) & \(A\) (s) & \(P\) & \(A\)\\
\midrule
Fast-RUA & 90.00 & 100.00 & 90.00 & 79.00 & 89.75 & 8.99 & 8.78 & 8.82 & 15.04 & \(1.00\times\) & \(1.00\times\)\\
Static Controller & 90.00 & 100.00 & 80.00 & 77.00 & 86.75 & 6.76 & 7.21 & 7.29 & 13.59 & \(1.22\times\) & \(1.11\times\)\\
\textbf{LazyRUA (Full)} & 90.00 & 100.00 & 88.00 & 77.00 & 88.75 & 6.62 & 7.06 & 7.14 & 13.38 & \(1.24\times\) & \(1.12\times\)\\
\bottomrule
\end{tabular*}
\end{table*}
\begin{table*}[!t]
\centering
\caption{\textbf{Paired outcomes and planner requests saved by suite.} Outcomes pair Fast-RUA (F) with LazyRUA (L) by start. Local counts programs executed without the planner. Extra is the signed difference in total program turns (L minus F). Net requests saved equal Local minus Extra. Speedups compare mean planner and active time within each suite.}
\label{tab:paired}
\small
\setlength{\tabcolsep}{2pt}
\renewcommand{\arraystretch}{1.00}
\begin{tabular*}{\textwidth}{@{\extracolsep{\fill}}lrrrrrrrrr@{}}
\toprule
Suite & Both solve & F only & L only & Neither & Local & Extra & Calls saved & \(P\) speedup & \(A\) speedup\\
\midrule
Spatial & 90 & 0 & 0 & 10 & 287 & -6 & 293 & \(1.47\times\) & \(1.19\times\)\\
Object & 100 & 0 & 0 & 0 & 455 & 45 & 410 & \(1.90\times\) & \(1.39\times\)\\
Goal & 88 & 2 & 0 & 10 & 205 & 33 & 172 & \(1.21\times\) & \(1.09\times\)\\
Long & 77 & 2 & 0 & 21 & 74 & 2 & 72 & \(1.04\times\) & \(1.02\times\)\\
\midrule
\textbf{Overall} & 355 & 4 & 0 & 41 & 1021 & 74 & 947 & \(1.24\times\) & \(1.12\times\)\\
\bottomrule
\end{tabular*}
\end{table*}

\begin{table}[!t]
\centering
\caption{\textbf{LIBERO configuration.} Methods in each matched group share the same device.}
\label{tab:settings}
\small
\setlength{\tabcolsep}{2pt}
\renewcommand{\arraystretch}{1.00}
\begin{tabular*}{\linewidth}{@{\extracolsep{\fill}}ll@{}}
\toprule
Component & Setting \\
\midrule
NVIDIA H100 80\,GB & 1 per matched group \\
Planner & Fast-RUA-27B-RL, BF16 \\
Serving & vLLM 0.35.0, eager \\
Decoding & Greedy, thinking off \\
Speculation & DFlash2, 7 draft tokens \\
Prefix cache & On, isolated per episode \\
Context / output & 65,536 / 512 tokens \\
Concurrency & 1 request per GPU \\
\midrule
Local inference & CPU \\
Planner projection & \(5{,}120 \rightarrow 64\) \\
Recurrent slots & \(4 \times 96\), 4 heads \\
Continuation & 145,899 parameters \\
Updates per refresh & At most 4 \\
Operation / contact cutoff & 0.65 / 0.65 \\
\bottomrule
\end{tabular*}
\end{table}

\subsection{Experimental Setup}
\label{sec:experimental-setup}

\paragraph{Benchmark protocol.}
We evaluate 40 LIBERO tasks \citep{liu2023libero} across Spatial, Object, Goal and Long. For each task we match ten starts by initial-state hash and score all episodes with the simulator's success predicate.

\paragraph{Data splits.}
For each task, we use initial states 40--49 for the observation and grasp routines. We train the continuation controller on states 0--8 (360 starts) and select its checkpoint on state 9 (40 starts). We use the same 400 starts (states 11--20) to compare controller designs during development and to evaluate the final policies. These states fall within the frozen planner's upstream training range.

\Needspace{4\baselineskip}
\paragraph{Comparison methods.}
\textbf{Fast-RUA} \citep{guo2026fastrua} requests a program from the frozen 27B planner on every turn. \textbf{LazyRUA} executes local programs under \cref{eq:route}. The \textbf{Static Controller} is trained separately with the same starts, capacity, templates and checks as LazyRUA. At every update during training and inference it uses \(Z_0\) in place of \(Z_{j-1}\) in \cref{eq:state}. Static retains the most recent planner context, the current feedback, the measurement record and the routine histories. This comparison tests the value of carrying the \emph{updated slots} across turns, with those other sources of information available to both controllers.

\subsection{Implementation}
\label{sec:implementation}

\paragraph{Training.}
We train the 145,899-parameter continuation controller on 5,225 windows, including 355 matched intervention pairs. Both branches remain in the same split. We keep the planner frozen and train observation and grasp routines separately. AdamW updates the continuation controller for 180 epochs with a cosine learning rate schedule from \(1.6\times10^{-3}\) to \(8\times10^{-5}\). We evaluate every five epochs and select epoch 170 by development loss, combining classification, position and representation errors.

\paragraph{Planner inference.}
We serve the same planner with vLLM \citep{kwon2023vllm}, DFlash \citep{chen2026dflash} and prefix caching enabled. After warm-up, we rotate the six possible orders of the three policies on the same GPU for each start. Episodes have distinct cache namespaces and image identifiers. Cache probes show zero hits on the first input and hits on repetition for all three policies. \Cref{tab:settings} lists the configuration.

\paragraph{Timing.}
Planner time \(P\) sums the latencies of all 27B requests in an episode. Decision time \(D\) adds state extraction and local inference. Active time \(A\) also includes perception and simulated execution. All three include failed episodes. We report speedups as ratios of mean times.

\subsection{Main Results}
\label{sec:main-results}

\begin{figure*}[!t]
\centering
\includegraphics[width=.94\textwidth]{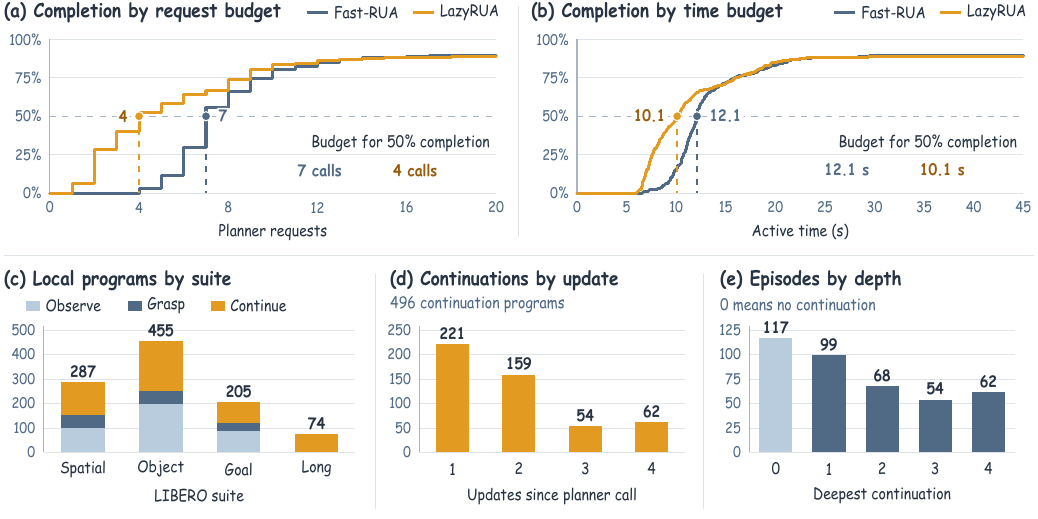}
\caption{\textbf{Completion under fixed budgets and the use of local programs.}
(a,b) Each curve gives the fraction of all 400 starts completed within a request or active time budget. Dots mark the first budget at which at least 200 episodes succeed. The full curves include all successful completions. (c) Local programs by suite and source. (d) Continuations by update index since the last planner request. (e) Each episode counts once at its deepest continuation, with zero denoting no continuation.}
\label{fig:depth}
\end{figure*}

\paragraph{Task success and planner demand.}
LazyRUA preserves Fast-RUA's success rates on Spatial (90\%) and Object (100\%) while saving 703 planner calls across these suites. Overall, it solves 355 of 400 episodes (88.75\%) versus 359 (89.75\%) for Fast-RUA (\cref{tab:main}). The four outcomes that differ split evenly between Goal and Long (\cref{tab:paired}). Requests fall from 3,594 to 2,647, with fewer calls on 279 starts and more on seven.

\paragraph{Net reduction in planner requests.}
Let \(N_F,N_L\) be the total numbers of turns for Fast-RUA and LazyRUA, \(C_F,C_L\) their planner calls and \(B\) the number of local programs. Each turn executes one program, so \(C_F=N_F\) and \(C_L=N_L-B\). Therefore
\begin{equation}
 C_F-C_L=B-(N_L-N_F).
 \label{eq:calls}
\end{equation}
LazyRUA runs 1,021 local programs but takes 74 more turns in total. These extra turns account for the difference between local executions and the 947 net calls saved. LazyRUA reduces total requests on 30 of 40 tasks. Spatial and Object contribute 703 of the savings. In Spatial, LazyRUA takes six fewer turns, so 287 local programs save 293 calls.

\paragraph{Planner and active time.}
Mean latency per request rises from 0.98 to 1.07\,s. With fewer requests, planner time per episode falls from 8.78 to 7.06\,s (\(1.24\times\)). The reduction remains after accounting for local inference, with decision time falling from 8.82 to 7.14\,s. Including perception and execution brings the speedup to \(1.12\times\), from 15.04 to 13.38\,s. On the 355 jointly solved episodes, active time falls from 12.86 to 10.86\,s.

\paragraph{Completion under fixed budgets.}\label{sec:budget}

For policy \(m\) and start \(i\), let \(s_{im}\) indicate success and \(c_{im}\) denote either the final call count or active time. We evaluate the empirical completion curve
\begin{equation}
 F_m(b)=\frac{1}{400}\sum_{i=1}^{400}s_{im}\,\mathbf{1}\{c_{im}\leq b\}.
 \label{eq:budget}
\end{equation}
We apply each budget to recorded episodes of the same policy. Failures remain in the denominator, and the agent receives no budget information. Panels (a) and (b) of \cref{fig:depth} report the two constraints separately.

\paragraph{Request budgets.}
With four calls available per episode, LazyRUA completes 210 starts (52.5\%) and Fast-RUA \mbox{completes} 11 (2.75\%). Fast-RUA first crosses 50\% at seven calls, where it completes 222 starts compared with 267 for LazyRUA. The gap thus narrows from 199 completions to 45 over three additional calls.

\paragraph{Active time budgets.}
At 10.1\,s, LazyRUA has completed 202 starts and Fast-RUA 71. Fast-RUA reaches 202 completions at 12.1\,s, by which point LazyRUA has completed 263. Perception and movement still consume time as requests fall. As the budgets grow, the curves converge and Fast-RUA ultimately completes four more episodes. The ranking depends on the budget.

\paragraph{Variation across tasks.}
We resample ten tasks per suite with replacement, keeping each task's starts and policies together. Over 10,000 paired bootstrap draws, the 95\% percentile intervals are \([1.17,1.34]\) for planner speedup and \([1.09,1.16]\) for active time speedup. The intervals for success differences in percentage points are \([-2.25,0.00]\) against Fast-RUA and \([0.00,5.50]\) against Static, taking LazyRUA minus the comparator. These intervals quantify variation across tasks under a fixed model and execution configuration.

\begin{figure*}[!t]
\centering
\includegraphics[width=\textwidth]{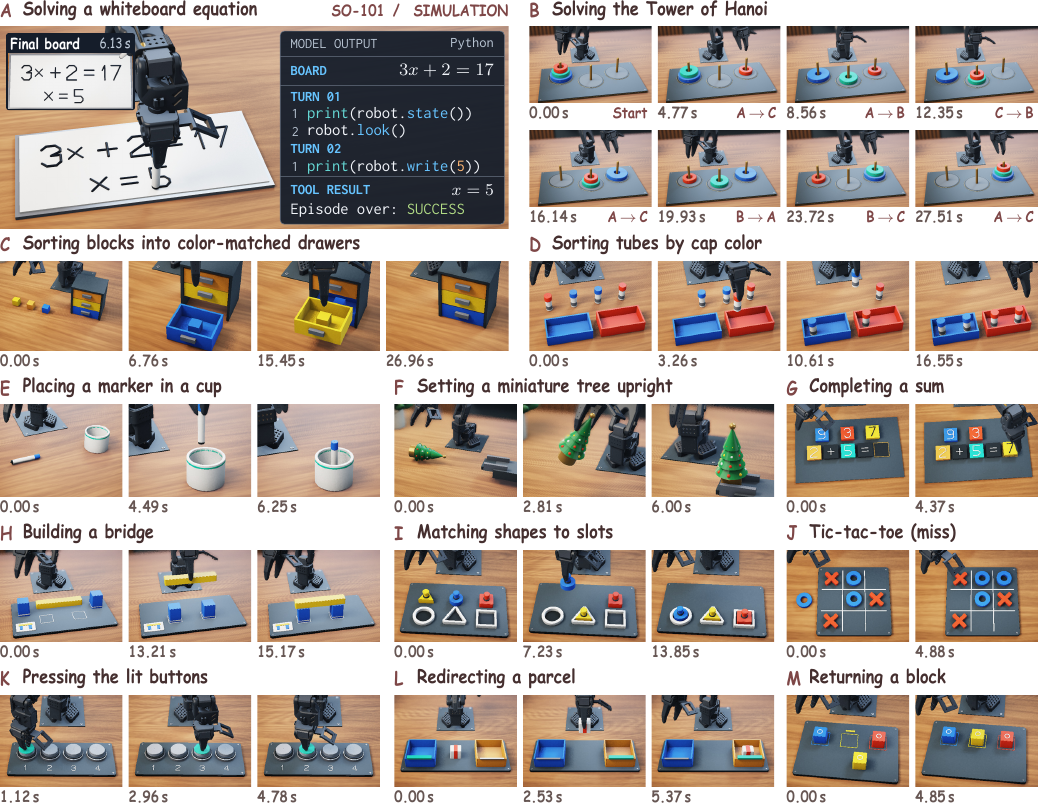}
\caption{\textbf{Program execution on a simulated SO-101.} The 27B planner generated all 39 programs across 13 tasks. Panels A--G adapt tasks from \citet{guo2026fastrua}. Panels H--M cover six additional tasks. In J the agent misses the winning move. Replay times combine recorded decision latency and scripted motion.}
\label{fig:hardware}
\end{figure*}

\titlespacing*{\paragraph}{0pt}{8pt plus 1pt minus 1pt}{.48em}

\subsection{Qualitative Analysis}
\label{sec:qualitative-analysis}

\paragraph{Program granularity on the simulated SO-101.}
A single planner call can cover several motions. In the Hanoi task (\cref{fig:hardware}B), one program specifies all seven moves, leaving no intermediate request to skip. In the marker task (E), the controller defers all three motions to the planner after inspection.

\paragraph{Motion parameters on Goal.}
On all ten starts of Goal task~4, LazyRUA and Static produce the same first three programs. Their fourth programs use the same motion template but differ in \emph{where} to move. On the seven starts solved only by LazyRUA, its target is 14.8--31.4\,mm higher than Static's. The two controllers also predict different horizontal offsets. Static exhausts its 300-step budget on all seven starts.

\Needspace{7\baselineskip}

\paragraph{Local validity and task progress.}
On Goal task~4, start~15, Fast-RUA succeeds in six turns. LazyRUA executes four of eleven programs locally, makes seven planner calls and fails. Five additional turns outweigh the four local programs (\cref{eq:calls}). A program can satisfy its immediate preconditions without making progress toward the task predicate.

\paragraph{Limited coverage on Long.}
Fast-RUA averages 14.63 calls on Long, yet 65 of 100 LazyRUA episodes have no local continuation. All 74 local programs in this suite are continuations. The observation and grasp routines that supply 525 local programs on the other suites provide none here. Only one episode reaches a continuation at depth two or greater. Total requests fall on four of ten Long tasks. LazyRUA saves 72 requests relative to Fast-RUA for a \(1.02\times\) active time speedup. It solves the same 77 starts as Static and makes five more requests. On Long task~1, start~17, Fast-RUA and LazyRUA agree for nine programs before LazyRUA transports locally. Both make 17 requests. Fast-RUA succeeds in 408 control steps and LazyRUA exhausts the limit of 520.

\Needspace{18\baselineskip}

\subsection{Ablation Studies}
\label{sec:ablation-studies}

\begin{table}[!t]
\centering
\caption{\textbf{Local execution variants.} All methods use the same 400 starts. Calls and times (s) are per-episode means including failures. Static is trained without carrying the updated slots forward.}
\label{tab:closed-controls}
\small
\setlength{\tabcolsep}{1.3pt}
\renewcommand{\arraystretch}{1.16}
\begin{tabular*}{\linewidth}{@{\extracolsep{\fill}}lrrrrr@{}}
\toprule
Variant & Solved & Calls & \(P\) & \(D\) & \(A\)\\
\midrule
\textbf{LazyRUA (Full)} & 355/400 & 6.62 & 7.06 & 7.14 & 13.38\\
\midrule Static Controller & 347/400 & 6.76 & 7.21 & 7.29 & 13.59\\
Geometry-only & 300/400 & 6.91 & 7.00 & 7.06 & 13.79\\
Local Routines & 351/400 & 7.86 & 7.73 & 7.80 & 14.20\\
w/ confidence cutoff & 356/400 & 6.74 & 6.98 & 7.06 & 13.37\\
\bottomrule
\end{tabular*}
\end{table}

\paragraph{Coverage by operation.}
Of the 1,021 local programs, 387 obtain observations, 138 attempt grasps and 496 continue from feedback (\cref{fig:depth}c). The continuations comprise 280 transports, 201 releases and 15 inspections. To measure how these programs affect whole trajectories, we compare policies on matched starts and devices (\cref{tab:closed-controls}).

\paragraph{Observation and grasp routines.}
\textbf{Local Routines} retains the observation and grasp networks and omits planner-conditioned contact confirmation and continuation. It saves 451 requests relative to Fast-RUA. Adding both planner-conditioned functions saves another 496 calls and reduces mean active time by 0.82\,s. On the ten starts with different outcomes, seven favor LazyRUA and three favor Local Routines.

\paragraph{Geometry-only control.}
\textbf{Geometry-only} extends Local Routines with transport and release after confirmed holding. It targets the destination center and can try interior offsets if a previous placement occupies it. It uses the same motion templates and geometric checks without the slot controller. On Object both policies solve all 100 starts and Geometry-only saves 32 calls over LazyRUA. Across suites, however, 57 starts succeed only with LazyRUA and two only with Geometry-only. Spatial accounts for 42 of these 57 wins. Geometry-only spends 0.06\,s less per episode on the planner but 0.41\,s more in active time. Program generation time alone misses this reversal.

\paragraph{Static planner context.}
Static saves 889 of the 947 requests saved by LazyRUA relative to Fast-RUA (\cref{tab:main}). With the same prompt initialization and new evidence, it can often instantiate a program without carrying a previous slot update forward. In particular, the measurement record already tracks the last known pose, holding status and occupied sites. These inputs remain informative even several turns after a planner call.

\paragraph{Incremental value of state history.}
Relative to Static, LazyRUA reduces mean active time by 0.21\,s and succeeds on all eight starts where the outcomes differ. Goal task~4 accounts for seven of the eight additional successes and 56 of the 58 additional requests saved by recurrent updates. On this task, LazyRUA solves nine of ten starts with 24 planner calls, compared with two successes and 80 calls for Static. The remaining success comes from Goal task~2.

\paragraph{Continuation depth.}
A continuation uses the second or a later update in 184 episodes (\cref{fig:depth}d,e). Depth measures the opportunity to use earlier updates. On Object, 52 episodes reach the fourth update for a continuation, yet Static and LazyRUA solve every start. Their outcomes also agree on Spatial. LazyRUA saves just 34\,ms per episode on Object and 23\,ms on Spatial. Across the other nine Goal tasks, LazyRUA makes four more calls than Static in total, bringing the net savings on Goal to 52 requests.

\paragraph{Additional confidence threshold.}
Adding a confidence cutoff of \(0.95\) to the validity checks adds 47 requests and changes one outcome. On Goal task~2, start~11, it rejects a wrist-depth query at turn three (score \(0.59\)). The planner takes over and the agent succeeds in 8.2\,s with two calls. LazyRUA accepts the query and eventually fails after 36 calls and 43.3\,s. The stricter policy saves 35.1\,s on this start but spends an extra 28.9\,s on the other 399 combined. This single recovery accounts for its small overall time advantage.

\section{Limitations}

Local execution requires a supported instruction and reliable measurements. The validity checks assess whether the robot can execute the next operation. A feasible action can still lead to extra recovery steps, as in Goal task~4. Our paired examples vary gripper height at closure. How the controller responds to other changes in contact, object pose and occlusion remains open.

\section{Conclusion}
\textbf{LazyRUA} shows how a single planner call can guide multiple rounds of sensing and action. By separating \textit{what to do} from \textit{where to act}, a lightweight controller can turn measurements that arrive after planning into executable commands. Across 400 LIBERO starts, LazyRUA retains 355 of Fast-RUA's 359 successes with 26.3\% fewer planner calls. At 50\% completion, the call budget falls from seven to four calls per episode and the active-time budget from 12.1 to 10.1 s. The robot can respond to feedback at every turn while reserving replanning for decisions it cannot resolve locally.

\setlength{\bibsep}{3pt plus 0.5pt minus 0.4pt}
\renewcommand{\bibfont}{\fontsize{10.2}{12.25}\selectfont\interlinepenalty=10000}
\renewcommand{\bibsection}{\section*{References}}
\flushcolsend\clearpage\raggedend
\bibliographystyle{abbrvnat}
\bibliography{LoopRUA}
\end{document}